\documentclass[10pt,conference]{IEEEtran}

\usepackage{cite}

\ifCLASSINFOpdf
   \usepackage[pdftex]{graphicx}
   \graphicspath{{figs/}}
   \DeclareGraphicsExtensions{.pdf,.jpeg,.png}
\else
   \usepackage[dvips]{graphicx}
   \graphicspath{{figs/}}
   \DeclareGraphicsExtensions{.eps}
\fi

\usepackage[cmex10]{amsmath}
\usepackage{amsthm}

\usepackage{algorithmic}
\usepackage{array}
\ifCLASSOPTIONcompsoc
    \usepackage[caption=false,font=normalsize,labelfont=sf,textfont=sf]{subfig}
\else
  \usepackage[caption=false,font=footnotesize]{subfig}
\fi

\usepackage{url}
\usepackage{hyperref}
\usepackage{graphicx}
\usepackage{svg}
\usepackage{booktabs}
\usepackage{makecell}

\DeclareUnicodeCharacter{0394}{\ensuremath{\Delta}}

\newif\iffinal
\finaltrue  
\newcommand{\cmtid}{17}

\iffinal
\else
\usepackage[switch]{lineno}
\fi

\begin{document}

%
\thispagestyle{empty}
\onecolumn
\linespread{1.2}\selectfont{}
{\noindent\Huge IEEE Copyright Notice}\\[1pt]

{\noindent\large Copyright (c) 2026 IEEE

\noindent Personal use of this material is permitted. Permission from IEEE must be obtained for all other uses, in any current or future media, including reprinting/republishing this material for advertising or promotional purposes, creating new collective works, for resale or redistribution to servers or lists, or reuse of any copyrighted component of this work in other works.}\\[1em]

{\noindent\Large Accepted to be published in:\\Proceedings of the 39th SIBGRAPI Conference on Graphics, Patterns and Images (SIBGRAPI'26), September 29 -- October 2, 2026.}\\[1in]

{\noindent\large Cite as:}\\[1pt]

{\setlength{\fboxrule}{1pt}
 \fbox{\parbox{0.7\textwidth}{G. F. Azevedo and T. A. Almeida, ``How Much Context Do 3D Object Detectors Need? An Oracle-Based Sensitivity Analysis'' in \emph{2026 39th SIBGRAPI Conference on Graphics, Patterns and Images (SIBGRAPI)}, Goiânia, GO, Brazil, 2026, pp. 1--6}}}\\[1in] 
 
{\noindent\large BibTeX:}\\[1pt]

{\setlength{\fboxrule}{1pt}
 \fbox{\parbox{0.95\textwidth}{
 @InProceedings\{SIBGRAPI\_2026\_Azevedo,
 
 \begin{tabular}{lll}
  & author    & = \{G. F. \{Azevedo\} and 
                    T. A. \{Almeida\}\},\\
			   
  & title     & = \{How Much Context Do 3D Object Detectors Need? An Oracle-Based Sensitivity Analysis\}, \\
			   
  & pages     & = \{1--6\},\\
  
  & booktitle & = \{2026 39th SIBGRAPI Conference on Graphics, Patterns and Images (SIBGRAPI)\},\\
  
  & address   & = \{Goiânia, GO, Brazil\},\\
  
  & month     & = \{September 29 -- October 2\},\\
  
  & year      & = \{2026\},\\
  
  & publisher & = \{\{IEEE\}\},\\
  
  \end{tabular}
  
\}
 }}}

\twocolumn
\linespread{1}\selectfont{}
\clearpage

\title{How Much Context Do 3D Object Detectors Need? An Oracle-Based Sensitivity Analysis}

\iffinal
\author{
\IEEEauthorblockN{
Gregório F. Azevedo, Tiago A. Almeida
}
\IEEEauthorblockA{
Intelligent Systems and Data Science Lab (LaSID)\\
Federal University of São Carlos (UFSCar), Sorocaba, São Paulo, Brazil\\
Email: gregorio.fornetti@estudante.ufscar.br, talmeida@ufscar.br
}}

\else
  \author{SIBGRAPI Paper ID: \cmtid \\ }
  \linenumbers
\fi

\maketitle

\begin{abstract}
Modern LiDAR-based 3D object detection operates on increasingly dense point clouds, where background regions dominate the data, imposing a massive, often redundant computational burden. Our spatial analysis of the nuScenes dataset reveals that over 90\% of points belong to background classes, which typically contribute zero value to bounding box localization.  By leveraging pointwise semantic ground-truth annotations, we isolate the intrinsic impact of spatial context on deep perception stacks. We subject six distinct pillar- and voxel-based architectures to a clean-slate evaluation in fully filtered environments, alongside a controlled analysis of spatial context scaling to measure background dependence. Our empirical findings uncover a sharp architectural asymmetry: while pillar-based frameworks achieve the highest absolute gains in detection accuracy (up to $\mathbf{+28.8\%}$ mAP), voxel-based detectors exploit spatial sparsity to secure dramatic computational savings, slashing complexity by up to $\mathbf{50.7\%}$ GFLOPS. Furthermore, we track end-to-end carbon footprints, demonstrating an $\mathbf{81.5\%}$ drop in estimated $\mathbf{CO_{2}}$ emissions for localized inference. This systematic exploration maps the trade-offs among geometric detail, localized context, and system latency, providing foundational insights for designing next-generation 3D object detectors. The source code for our experiments is publicly available at \url{https://github.com/UFSCar-LaSID/bg_gt_filter}.
\end{abstract}

\IEEEpeerreviewmaketitle

\section{Introduction}

Point clouds are fundamental to modern perception systems, providing highly accurate three-dimensional representations of the physical environment. Unlike traditional RGB images, point clouds directly encode spatial and geometric structures, enabling perception stacks to estimate object shape, size, depth, orientation, and position with high precision~\cite{zhou2018voxelnet}. Consequently, 3D object detection from point clouds has become a critical enabling technology across numerous domains, including autonomous driving~\cite{caesar2020nuscenes,zhou2018voxelnet}, vulnerable road user safety~\cite{silva2025vulnerable,zhang2020automatic}, indoor robotics~\cite{rukhovich2023tr3d,wang2019multiviewa}, augmented reality~\cite{rukhovich2023tr3d}, and autonomous agriculture~\cite{qin2023lidarbased}.

Recent advancements in LiDAR technology have exponentially increased point cloud density, with modern sensors generating over 1.4 million points per second~\cite{caesar2020nuscenes}. While this high density of geometric data enriches scene representation, it also imposes a massive computational burden, severely constraining real-time processing. To mitigate this overhead, recent studies have proposed background (BG) filtering techniques~\cite{chen2024voxel,zhao2023ada3d} to discard points that are irrelevant to bounding box localization. In autonomous driving scenarios, static environmental elements, such as roads, sidewalks, vegetation, and buildings, typically contribute little to no value for dynamic object detection. By systematically eliminating redundant information, BG filtering accelerates inference speeds and improves detection accuracy.

Motivated by the growing emphasis on efficient 3D perception, this work investigates the intrinsic structural impact of background information on LiDAR-based object detection frameworks. Rather than proposing another heuristic or a deployment-ready filtering module, this study serves as a foundational sensitivity analysis.  By abstracting away the inherent prediction noise of  segmentation models, this approach cleanly isolates the underlying dependency of varying detection architectures on their surrounding spatial context.

The main contributions of this work are:
\begin{itemize}
    \item A comprehensive spatial analysis of the nuScenes~\cite{caesar2020nuscenes} dataset, quantifying the severe imbalance between foreground and background point distributions, and an investigation of outlier frames.
    
    \item The establishment of a near-ideal, voxel-based background filtering pipeline driven by pointwise semantic annotations, designed to isolate the theoretical limits of spatial redundancy.
    
    \item Evaluation of background removal across six distinct pillar- and voxel-based 3D object detectors, assessing both geometric accuracy (mAP, NDS) and system efficiency (GFLOPS, FPS, GPU memory footprint, and estimated CO$_2$ emissions).
    
    \item A controlled spatial context scaling analysis that progressively alters background preservation levels, explicitly mapping the context dependency and architectural asymmetry between voxel and pillar frameworks.
\end{itemize}

\section{Related Work}

The literature encompasses diverse approaches to background filtering in LiDAR point clouds. For stationary roadside sensors, the problem is inherently constrained, as the geometric background remains temporally static. For example, 3D-DSF~\cite{wu2017automatic} accumulates multiple LiDAR sweeps and partitions the data into voxels, conceptually similar to VoxelNet~\cite{zhou2018voxelnet}. Background regions are then identified using simple density heuristics, discarding voxels whose point counts exceed a predefined static threshold.

While density-based thresholding is effective for fixed infrastructure, the ego-motion of vehicle-mounted LiDAR renders these techniques ineffective. Consequently, modern filtering pipelines for autonomous driving rely heavily on deep learning paradigms. For instance, Ada3D~\cite{zhao2023ada3d} dynamically prunes redundant background voxels utilizing a hybrid sparse-dense architecture. Point cloud features are initially extracted via stacked sparse 3D convolutions, projected onto a dense 2D plane to predict spatial background scores with 2D CNNs, and then filtered before being reprojected into 3D space.

Beyond autonomous driving, background mitigation is critical for resource-constrained indoor service robots. Wang et al.~\cite{wang2019multiviewa} employed an unsupervised segmentation algorithm based on locally convex connected patches (LCCP) to actively decouple foreground objects from static room geometries. By discarding irrelevant points before the detection head, their framework significantly improved overall perceptual accuracy.

Similarly, in agricultural automation, managing massive volumes of sensor data is a primary computational bottleneck. Qin et al.~\cite{qin2023lidarbased} addressed this by adapting focal sparse convolutional networks~\cite{chen2022focala} to reduce the computational footprint on background voxels explicitly. This strategy dynamically reallocates processing capacity toward structurally relevant foreground elements, yielding simultaneous improvements in both bounding box precision and inference latency.

In contrast to the aforementioned literature, which primarily focuses on engineering novel filtering algorithms or lightweight network components, our study performs a foundational structural analysis. Rather than introducing another heuristic or learned segmenter, we leverage pointwise ground-truth semantic annotations to simulate near-ideal background removal.  This unique, oracle-based approach allows us to cleanly map how varying 3D detection architectures natively depend on the surrounding environmental context.

\section{Background Filtering}

We implement a voxel-based background filtering strategy that strictly eliminates irrelevant regions from LiDAR point clouds while preserving foreground objects for 3D detection. By leveraging semantic pointwise ground-truth (GT) annotations, we perform oracle-level filtering. This controlled environment ensures that our downstream architectural analysis remains completely decoupled from the prediction errors and noise inherent to heuristic segmentation models.

The pipeline initially partitions each point cloud into a regular three-dimensional voxel grid, following standard spatial discretization paradigms established by frameworks like VoxelNet~\cite{zhou2018voxelnet}. The filtering logic is conservative: a voxel is discarded if all of its constituent points belong to background classes. Conversely, if a voxel encapsulates even a single foreground point, the entire spatial volume is retained.

Our base voxel resolution is set to $(0.075, 0.075, 0.2)$ meters, the same configuration utilized in BEVFusion~\cite{liu2023bevfusion}. Empirical profiling confirms that this fine-grained resolution is highly effective, filtering out over 99.7\% of all background points without compromising immediate object boundaries.

\begin{figure}[h]
    \centering
    \includegraphics[width=0.6\columnwidth]{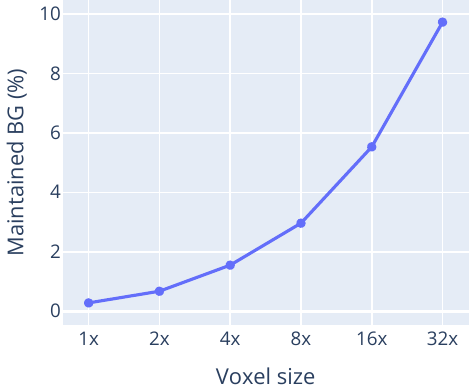}
    \caption{Percentage of background points retained after voxel-based filtering as voxel size increases from $1\times$ to $32\times$.}
    \label{fig:voxel_size_vs_maintained_bg}
\end{figure}

To execute the spatial context sensitivity analysis, we generate secondary filtered point clouds by scaling the base voxel dimensions by multipliers of $2\times$, $4\times$, $8\times$, $16\times$, and $32\times$. Because larger voxels encapsulate greater spatial volumes, they are statistically more likely to capture a mix of foreground and background points. Consequently, scaling the grid artificially preserves a broader spatial context around target objects. Figure~\ref{fig:voxel_size_vs_maintained_bg} illustrates the relationship between the scaling multiplier and the aggregate percentage of preserved background points.

The purpose of these additional filtering levels is to analyze the dependence of detection models on background context. This setup allows us to investigate how much contextual background information is necessary for accurate detection and how sensitive different detector architectures are to the removal of surrounding scene information.

\section{Materials and Methods}

This section details the framework designed to isolate the influence of spatial context on LiDAR-based 3D object detection. We first present the dataset and a statistical analysis of its foreground-background distribution. Next, we outline the distinct structural paradigms of the evaluated voxel- and pillar-based architectures. Finally, we establish the experimental protocol, detailing the training configurations, controlled filtering regimes, and the performance metrics utilized to benchmark system performance.

\subsection{Dataset}

We evaluate our framework on the nuScenes dataset~\cite{caesar2020nuscenes,fong2022panoptic}, an important benchmark for autonomous driving perception. NuScenes was selected because it provides both 3D bounding box annotations for object localization and pointwise semantic labels for LiDAR segmentation, which are essential prerequisites for our oracle-based filtering methodology. Across all analyses, we exclude points belonging to the \textit{ego vehicle} class. These points represent the data-collection platform and are filtered during standard LiDAR preprocessing.

To quantify the spatial imbalance inherent in autonomous driving environments, we analyzed the statistical distributions of point cloud semantic classes. The findings reveal a massive spatial asymmetry: background classes account for approximately 90.8\% of all points in the dataset. The five most densely populated classes—\textit{driveable}, \textit{manmade}, \textit{vegetation}, \textit{terrain}, and \textit{sidewalk}—are exclusively background categories. Strikingly, the \textit{driveable} surface and \textit{manmade} structures alone constitute 58.36\% of the entire point cloud volume.

\begin{figure}[htb]
    \centering
    \includegraphics{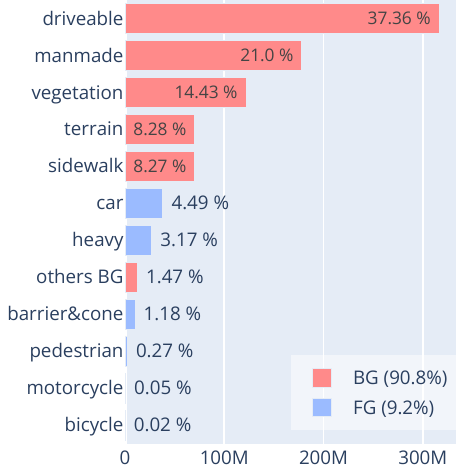}
    \caption{Distribution of foreground and background point proportions across semantic classes in the nuScenes dataset.}
    \label{fig:bg_fg_proportion_bars}
\end{figure}

Conversely, the \textit{car} class dominates the foreground objects, comprising 4.49\% of the dataset. The second most representative foreground category is \textit{heavy} (trucks, buses, trailers, construction vehicles), accounting for 3.17\%. Vulnerable road users, such as pedestrians, cyclists, and motorcyclists, are severely underrepresented, collectively forming less than 0.5\% of the data. Figure~\ref{fig:bg_fg_proportion_bars} illustrates this semantic distribution. For visualization, the class \textit{others BG} aggregates, for example, \textit{sensor noise} and \textit{debris}. For more details, the full class mapping is available on our repository.

\begin{figure}[htb]
    \centering
    \includegraphics[width=\columnwidth, trim=0 2cm 0 2cm, clip]{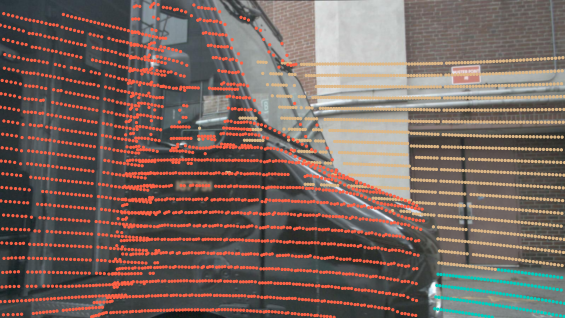}\vspace{0.05cm}
    
    \includegraphics[width=\columnwidth, trim=0 1.0cm 0 4.0cm, clip]{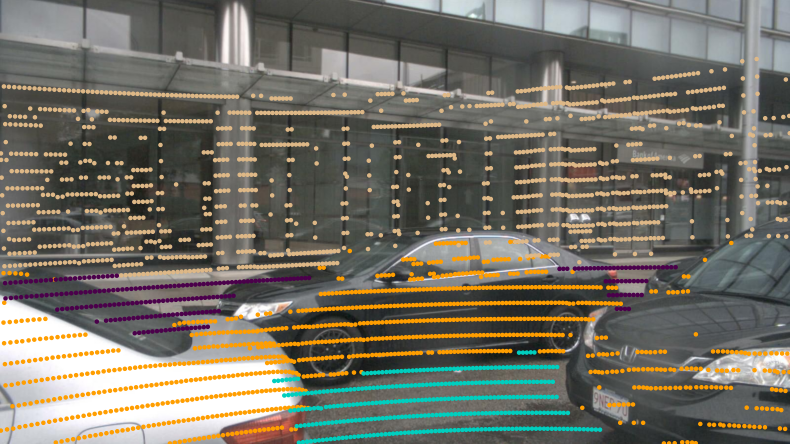}
    
    \caption{Examples of outlier samples with low background proportions. In the upper image, a large nearby vehicle occupies a significant portion of the LiDAR field of view. In the bottom image, a crowded traffic scene similarly results in a high density of foreground points.}
    \label{fig:outlier_examples}
\end{figure}

We also conducted a distributional analysis to identify outliers where this  background majority shifts. At the frame level, 1,788 samples (5.24\%) are outliers, with background concentrations below 73\%. A visual analysis of all identified outlier samples revealed that they consistently contain large vehicles, such as trucks and vans, positioned very close to the ego vehicle. These nearby objects occupy a substantial portion of the LiDAR field of view, significantly increasing the proportion of foreground points. More specifically, 1,427 samples (79.81\%) belong to this category, while the remaining 361 samples (20.19\%) correspond to generally crowded traffic scenes. Figure~\ref{fig:outlier_examples} illustrates examples of both types of samples.

\begin{figure}[htb]
    \centering
    \includegraphics{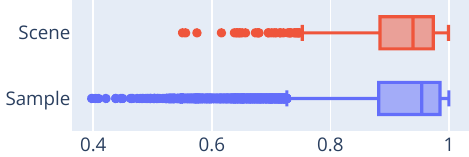}
    \caption{Boxplots of background point proportions at frame and scene levels in the nuScenes dataset.}
    \label{fig:bg_proportions_box_plot}
\end{figure}

At the broader sequence level, 34 scenes (4\%) were flagged as outliers with background percentages below 75\%. Figure~\ref{fig:bg_proportions_box_plot} provides comparative boxplots of background proportions across both frame and scene granularities. This confirms that while the dataset is structurally dominated by background points, localized traffic density and heavy-vehicle occlusion can momentarily invert spatial priors.

\subsection{3D Object Detection Methods}

To map the architectural asymmetries of spatial context dependency, this work evaluates both voxel-based and pillar-based detection architectures. These families differ fundamentally in how they discretize 3D space and extract features, allowing us to evaluate how spatial filtering affects heavily sparse 3D convolutions versus collapsed 2D BEV processing.

Voxel-based frameworks partition the point cloud into a regular 3D grid, analogous to our background filtering strategy. Intravoxel point features are aggregated, creating a highly sparse 3D tensor. This tensor is subsequently processed by sparse 3D convolutional neural networks that  exploit spatial sparsity by performing operations exclusively on occupied voxels. We evaluate two models in this category: BEVFusion-LiDAR~\cite{liu2023bevfusion} (BEVFusion-L) and CenterPoint-V~\cite{yin2021centerbased}. While sharing a voxel backbone, BEVFusion-L utilizes a transformer-based detection head, whereas CenterPoint relies on a highly optimized, fully convolutional 2D head.

We also evaluate modified versions of BEVFusion-L and CenterPoint-V, referred to in this work as BEVFusion-LiDAR 3D Heavier (BEVFusion-L 3Dh) and CenterPoint-V 3Dh. The purpose of this modification is to investigate whether models with higher computational complexity concentrated in the sparse 3D stage benefit more significantly from background removal. In the original architectures, the sparse 3D backbone employs convolutional blocks with channel configuration $(2\times16, 3\times32, 3\times64, 3\times128)$, while the dense 2D backbone uses $(5\times128, 5\times256)$ channels. In the modified version, the sparse 3D backbone complexity is increased to $(4\times16, 5\times32, 5\times64, 5\times128)$, whereas the 2D backbone is simplified to $(1\times128, 1\times256)$.

In contrast, pillar-based architectures bypass 3D spatial discretization, representing the point cloud as a 2D grid of vertical columns (pillars) in the BEV plane. Because the vertical dimension is collapsed early during feature extraction, these models eliminate the need for computationally expensive sparse 3D convolutions. To ensure robustness within this paradigm, we evaluate PointPillars~\cite{lang2019pointpillars}, CenterPoint-Pillar~\cite{yin2021centerbased}, and shape signature networks (SSN)~\cite{zhu2020ssn}. 

\subsection{Experimental Design}

We execute all evaluations using the official training and validation splits of the nuScenes dataset~\cite{caesar2020nuscenes}. Following standard benchmark protocols, models are trained on the training partition and evaluated strictly on the validation partition.

To analyze the influence of background removal during training, each model was trained under two different configurations. The first configuration used the original unfiltered point clouds, while the second used point clouds filtered with the proposed voxel-based background filtering method employing the base voxel size.

Furthermore, we conduct a controlled context sensitivity analysis. Taking the pre-trained baseline models (trained on unfiltered data), we systematically evaluate their inference performance on point clouds filtered with progressively increasing voxel multipliers. By artificially retaining expanding regions of background context around the target objects, this setup maps the sensitivity and performance degradation curves of different architectures as spatial context is removed.

The evaluated models were compared using both detection accuracy and computational efficiency metrics. Detection performance was measured using mean average precision (mAP) and the nuScenes detection score (NDS), the standard metrics adopted by the nuScenes benchmark for 3D object detection.

Computational complexity was evaluated using floating-point operations (FLOPS), GPU memory consumption, estimated CO$_2$ emissions, and inference speed measured in frames per second (FPS). FPS measurements were performed using batch sizes of 1 and 5 to evaluate model performance under different processing conditions. Batch size 1 is common in real-time inference scenarios in autonomous driving systems, where each LiDAR frame must be processed individually with minimal latency. In contrast, batch size 5 is commonly used in training pipelines and offline processing, where multiple samples are processed simultaneously to improve hardware utilization and overall computational efficiency.

All network architectures are implemented utilizing the MMDetection3D\footnote{MMDetection3D. Available at: \url{https://github.com/open-mmlab/mmdetection3d}. (visited on \today)} framework. End-to-end carbon emissions were tracked using the \texttt{codecarbon}\footnote{CodeCarbon. Available at: \url{https://github.com/mlco2/codecarbon}. (visited on \today)} library. Experiments were executed on a dedicated server equipped with an NVIDIA RTX 3090 GPU and an Intel Xeon E5-2630 v4 CPU. To ensure reproducibility, the source code and experimental configurations used in this work are publicly available at \url{https://github.com/UFSCar-LaSID/bg_gt_filter}.

\section{Results and Discussions}

This section presents the empirical findings of our spatial context sensitivity analysis. The experimental framework was  designed to address the following research questions:

\begin{itemize}
\item \textbf{RQ1}: Do 3D object detection models inherently achieve improvements in geometric accuracy and systemic efficiency when isolated from background data via GT-based filtering? How do the structural paradigms of voxel- and pillar-based architectures diverge under these conditions?

\item \textbf{RQ2}: To what extent do pre-trained models rely on spatial context? Does preserving progressively larger spatial regions of background information mitigate detection degradation, and how sensitive are different architectural families to this context stripping?

\item \textbf{RQ3}: Does shifting computational complexity into the sparse 3D processing stage  yield compounded efficiency and accuracy benefits under background filtering compared to standard baselines?

\item \textbf{RQ4}: Can a learned background filtering model approximate the benefits of the ideal GT-based filtering strategy? 

\end{itemize}

To address \textbf{RQ1}, Table~\ref{tab:results} benchmarks the performance of all evaluated architectures, trained and tested on raw point clouds, against their counterparts trained and evaluated in our near-ideal filtered environments. The results indicate that all models achieved improvements across all evaluated metrics when background filtering was applied.

\begin{table*}[htpb]
    \caption{Performance results of the models. $\uparrow$ indicates that higher values are better and $\downarrow$ that lower values are better. Values in parentheses indicate the percentage improvement over the unfiltered baseline. Models marked with $^*$ are trained and evaluated using filtered point clouds. Underlined values denote the best overall result and bold the largest percentage improvement.}
    \centering
    \begin{tabular}{lccccccc}
    \midrule
    Model & mAP $\uparrow$ & NDS $\uparrow$ & GFLOPS $\downarrow$ & Mem (GB) $\downarrow$ & FPS@1 $\uparrow$ & FPS@5 $\uparrow$ & CO$_2$ (g) $\downarrow$ \\
    \midrule
    BEVFusion-L & 0.643 & 0.691 & 246.09 & 2.81 & 21.8 & 38.6 & 2.51 \\
    BEVFusion-L$^*$ & \underline{0.672 (+4.5\%)} & \underline{0.704 (+1.9\%)} & 185.67 (-24.6\%) & 2.79 (-0.7\%) & 26.8 (+22.8\%) & 61.0 (+57.9\%) & 1.69 (-32.6\%) \\
    \midrule
    BEVFusion-L 3Dh & 0.639 & 0.691 & 230.48 & 2.8 & 17.2 & 32.9 & 3.1 \\
    BEVFusion-L 3Dh$^*$ & 0.666 (+4.3\%) & 0.702 (+1.5\%) & 113.65 (-50.7\%) & 2.78 (-0.7\%) & 22.1 (+28.1\%) & 65.9 (+100\%) & 1.58 (-49.0\%) \\
    \midrule
    CenterPoint-V & 0.557 & 0.642 & 163.53 & 1.06 & 14.5 & 26.4 & 3.27 \\
    CenterPoint-V$^*$ & 0.612 (+10.0\%) & 0.669 (+4.2\%) & 121.62 (-25.6\%) & 0.45 (-57.4\%) & 17.2 (+18.1\%) & 39.0 (+47.6\%) & 1.54 (-52.9\%) \\
    Ada3D & 0.548 (-1.62\%) & 0.636 (-1.20\%) & \textbf{--- (-56.9\%)} & --- (-61.7\%) & --- & --- & --- \\
    \midrule
    CenterPoint-V 3Dh & 0.568 & 0.65 & 167.3 & 1.06 & 11.5 & 22.8 & 3.29 \\
    CenterPoint-V 3Dh$^*$ & 0.605 (+6.6\%) & 0.664 (+2.0\%) & \underline{86.26 (-48.4\%)} & \underline{0.45 (-57.5\%)} & 12.1 (+4.9\%) & 35.0 (+53.8\%) & 1.9 (-42.3\%) \\
    \midrule
    CenterPoint-Pillar & 0.482 & 0.593 & 127.86 & 3.22 & 22.0 & 48.9 & 2.59 \\
    CenterPoint-Pillar$^*$ & 0.576 (+19.5\%) & 0.645 (+8.8\%) & 127.25 (-0.5\%) & 0.82 (-74.4\%) & \underline{34.5 (+56.9\%)} & \underline{71.1 (+45.2\%)} & \underline{1.4 (-46.0\%)} \\
    \midrule
    SSN & 0.461 & 0.579 & 237.34 & 4.1 & 9.3 & 19.3 & 9.29 \\
    SSN$^*$ & 0.558 (+21.1\%) & 0.635 (+9.8\%) & 231.96 (-2.3\%) & 0.8 (-80.5\%) & 20.9 (+124\%) & 32.0 (+65.7\%) & 2.01 (-78.4\%) \\
    \midrule
    PointPillars & 0.391 & 0.527 & 130.15 & 12.91 & 11.4 & 18.0 & 9.96 \\
    PointPillars$^*$ & \textbf{0.503 (+28.8\%)} & \textbf{0.586 (+11.2\%)} & 112.92 (-13.2\%) & \textbf{1.27 (-90.2\%)} & \textbf{27.7 (+144\%)} & \textbf{37.8 (+110\%)} & \textbf{1.84 (-81.5\%)} \\
    \bottomrule
    \end{tabular}
    \label{tab:results}
\end{table*}

However, these improvements uncover an architectural asymmetry. In terms of geometric detection accuracy, pillar-based paradigms achieved the largest absolute gains (e.g., $+28.8\%$ mAP for PointPillars). This suggests that 2D BEV representations are inherently more vulnerable to background noise and feature blurring during training and inference.

Conversely, voxel-based architectures secured the most dramatic reductions in computational complexity. Because these methods rely on  optimized sparse 3D convolutions, their computational overhead scales directly with voxel occupancy. By removing large portions of background voxels, sparse convolution operations become substantially more efficient, leading to greater reductions in computational complexity.

As shown in Table~\ref{tab:results}, pillar-based models achieve much larger reductions in memory usage than voxel-based methods, with PointPillars achieving up to a $90.2\%$ decrease. This happens because their memory consumption strongly depends on the number of non-empty pillars in the point cloud. Pillar-based models extract features from each point inside the pillars, so when the point cloud is filtered, fewer point features are computed and stored. This results in a significant overall reduction in memory usage across the entire pipeline.

Different behaviors were also observed regarding inference speed. Pillar-based models achieved larger FPS improvements at batch size 1, while voxel-based models demonstrated great expressive gains at batch size 5. This result indicates that pillar-based methods benefit more in real-time scenarios. In contrast, voxel-based methods achieve better hardware utilization improvements in throughput-oriented settings, such as training pipelines and offline inference. 

\begin{figure}[htb]
    \centering
    \includegraphics[width=1\columnwidth]{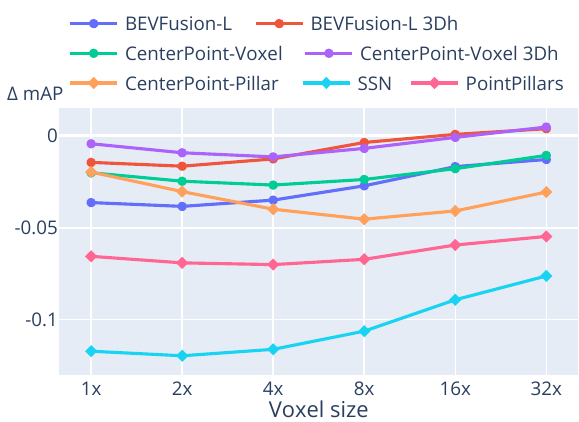}
    \caption{mAP degradation ($\Delta$mAP) of detection models evaluated with different voxel size multipliers, which preserve increasing amounts of background information.}
    \label{fig:delta_map_line_plot}
\end{figure}

To address \textbf{RQ2}, Figure~\ref{fig:delta_map_line_plot} maps the performance degradation ($\Delta$mAP) of pre-trained models subjected to filtered inference environments. By scaling the voxel multiplier, we systematically manipulate the volume of contextual background preserved around the foreground objects.

The sensitivity curves show that pillar-based models suffered the greatest mAP degradation when context was removed. This behavior suggests that these architectures rely more heavily on surrounding contextual information to perform accurate detections. Since pillar-based representations collapse the height dimension early in the pipeline, contextual background structures may provide important spatial cues that compensate for the loss of geometric detail. As the voxel multiplier increases, detection performance gradually approaches the baseline obtained with the original unfiltered point clouds.

\textbf{RQ3} explores the structural advantages of our custom BEVFusion-L 3Dh architecture. The results presented in Table~\ref{tab:results} show that both architectures achieved similar gains in detection accuracy metrics, including mAP and NDS. However, the BEVFusion-L 3Dh model demonstrated substantially greater reductions in GFLOPS, FPS@5, and estimated CO$_2$ emissions.

Furthermore, as illustrated in Figure~\ref{fig:delta_map_line_plot}, the BEVFusion-L 3Dh and CenterPoint-V 3Dh variants exhibited remarkable resilience, showing the smallest $\Delta$mAP degradation of any evaluated network when subjected to context removal. This indicates that architectures with higher-capacity sparse 3D reasoning possess superior geometric self-sufficiency, reducing their dependence on localized background context.

Finally, to address \textbf{RQ4}, we compared GT filtering with Ada3D~\cite{zhao2023ada3d} in Table~\ref{tab:results}. While GT-based filtering consistently improved detection accuracy, the learned filtering model introduced small reductions in detection performance. Interestingly, Ada3D produced slightly bigger reductions in FLOPs and memory consumption than the GT-based filter. This behavior is primarily explained by the dense 2D BEV backbone employed by CenterPoint-V, whose computational cost remains unaffected by increased sparsity. In contrast, Ada3D replaces this dense 2D backbone with a sparse alternative that leverages the additional sparsity introduced by background filtering, thereby improving computational efficiency.

\section{Conclusion}

This work presented a sensitivity analysis of spatial context in LiDAR-based 3D object detection. Rather than proposing a heuristic filter, we leveraged ground-truth semantic annotations to implement an oracle-level background removal strategy. This controlled environment allowed us to isolate the impact of spatial redundancy on both geometric accuracy and systemic efficiency across diverse detection architectures.

Our empirical evaluations confirm that rigorously eliminating irrelevant background points yields benefits across all tested frameworks, simultaneously boosting detection accuracy, lowering GPU memory footprints, accelerating inference throughput, and slashing estimated CO$_2$ emissions. Crucially, the analysis exposed an architectural asymmetry: while pillar-based representations achieved the highest absolute gains in detection accuracy, voxel-based architectures actively exploited the induced spatial sparsity to secure massive reductions in computational complexity.

The experiments with progressively larger voxel sizes showed that detection models depend on contextual background information. In general, preserving more of the nearby background reduced the loss of detection accuracy, indicating that surrounding scene context contributes to object recognition. However, the modified BEVFusion-L 3Dh architecture demonstrated lower sensitivity to background removal, suggesting that stronger sparse 3D feature extraction can reduce dependence on contextual information.

The findings of this work reinforce the importance of background filtering as a promising direction for improving the efficiency of LiDAR-based 3D object detection systems. The results indicate that substantial portions of LiDAR point clouds may be safely removed without compromising, and in some cases even improving, detection performance. This motivates further research on background-aware perception pipelines and more efficient sparse processing strategies.

We acknowledge that reliance on oracle segmentation represents an idealized scenario. Transitioning these insights into real-world autonomous navigation stacks introduces strict latency constraints and necessitates robustness against the prediction noise of lightweight, imperfect segmenters. Consequently, this work serves as an architectural baseline, mapping the potential of background-aware perception.

As future work, we intend to bridge the gap between theory and practical deployment by evaluating this pipeline with lightweight semantic segmenters to quantify downstream robustness against false-positive filtering noise. We also intend to study the impact of training-inference spatial context mismatches by evaluating how models perform under different background distributions. Additionally, we will expand this evaluation to high-density sensor topologies and fully sparse, window-based 3D detectors to determine if the architectural asymmetries observed here generalize to purely coordinate-driven paradigms. Finally, we aim to extend this spatial sensitivity framework to domains beyond autonomous driving, such as indoor robotics and precision agriculture.

\section*{Acknowledgment}

We gratefully acknowledge the support provided by the Brazilian agencies: Foundation for Research Support -- Fundep (Conecta 2030, Rota 2030/Linha V, grant 29271.02.01/2022.04-00) and National Center for High-Performance Computing in São Paulo (CENAPAD-SP).

\bibliographystyle{IEEEtran}

\begin{thebibliography}{10}
\providecommand{\url}[1]{#1}
\csname url@samestyle\endcsname
\providecommand{\newblock}{\relax}
\providecommand{\bibinfo}[2]{#2}
\providecommand{\BIBentrySTDinterwordspacing}{\spaceskip=0pt\relax}
\providecommand{\BIBentryALTinterwordstretchfactor}{4}
\providecommand{\BIBentryALTinterwordspacing}{\spaceskip=\fontdimen2\font plus
\BIBentryALTinterwordstretchfactor\fontdimen3\font minus \fontdimen4\font\relax}
\providecommand{\BIBforeignlanguage}[2]{{%
\expandafter\ifx\csname l@#1\endcsname\relax
\typeout{** WARNING: IEEEtran.bst: No hyphenation pattern has been}%
\typeout{** loaded for the language `#1'. Using the pattern for}%
\typeout{** the default language instead.}%
\else
\language=\csname l@#1\endcsname
\fi
#2}}
\providecommand{\BIBdecl}{\relax}
\BIBdecl

\bibitem{zhou2018voxelnet}
Y.~Zhou and O.~Tuzel, ``{VoxelNet}: End-to-end learning for point cloud based {3D} object detection,'' in \emph{Conference on Computer Vision and Pattern Recognition (CVPR)}.\hskip 1em plus 0.5em minus 0.4em\relax Salt Lake City, UT, USA: IEEE, 2018, pp. 4490--4499.

\bibitem{caesar2020nuscenes}
H.~Caesar, V.~Bankiti, A.~H. Lang, S.~Vora, V.~E. Liong, Q.~Xu, A.~Krishnan, Y.~Pan, G.~Baldan, and O.~Beijbom, ``{nuScenes}: A multimodal dataset for autonomous driving,'' in \emph{Conference on Computer Vision and Pattern Recognition (CVPR)}.\hskip 1em plus 0.5em minus 0.4em\relax Seattle, WA, USA: IEEE, Jun. 2020, pp. 11\,618--11\,628.

\bibitem{silva2025vulnerable}
R.~M. Silva, G.~F. Azevedo, M.~V.~V. Berto, J.~R. Rocha, E.~C. Fidelis, M.~V. Nogueira, P.~H. Lisboa, and T.~A. Almeida, ``Vulnerable road user detection and safety enhancement: A comprehensive survey,'' \emph{Expert Systems with Applications}, vol. 292, p. 128529, 2025.

\bibitem{zhang2020automatic}
Y.~Zhang, H.~Xu, and J.~Wu, ``An automatic background filtering method for detection of road users in heavy traffics using roadside {3-D} {LiDAR} sensors with noises,'' \emph{IEEE Sensors Journal}, vol.~20, no.~12, pp. 6596--6604, Jun. 2020.

\bibitem{rukhovich2023tr3d}
D.~Rukhovich, A.~Vorontsova, and A.~Konushin, ``{TR3D}: Towards real-time indoor {3D} object detection,'' in \emph{International Conference on Image Processing (ICIP)}.\hskip 1em plus 0.5em minus 0.4em\relax Kuala Lumpur, Malaysia: IEEE, Oct. 2023, pp. 281--285.

\bibitem{wang2019multiviewa}
L.~Wang, R.~Li, J.~Sun, X.~Liu, L.~Zhao, H.~S. Seah, C.~K. Quah, and B.~Tandianus, ``Multi-view fusion-based {3D} object detection for robot indoor scene perception,'' \emph{Sensors}, vol.~19, no.~19, p. 4092, Sep. 2019.

\bibitem{qin2023lidarbased}
J.~Qin, R.~Sun, K.~Zhou, Y.~Xu, B.~Lin, L.~Yang, Z.~Chen, L.~Wen, and C.~Wu, ``{LiDAR}-based {3D} obstacle detection using focal voxel {R-CNN} for farmland environment,'' \emph{Agronomy}, vol.~13, no.~3, p. 650, Feb. 2023.

\bibitem{chen2024voxel}
F.~Chen, Z.~Li, Z.~Zuo, and Y.~Wang, ``A voxel classification and deletion strategy for {LiDAR}-based {3D} object detection,'' in \emph{Chinese Control Conference (CCC)}.\hskip 1em plus 0.5em minus 0.4em\relax Kunming, China: IEEE, Jul. 2024, pp. 8963--8968.

\bibitem{zhao2023ada3d}
T.~Zhao, X.~Ning, K.~Hong, Z.~Qiu, P.~Lu, Y.~Zhao, L.~Zhang, L.~Zhou, G.~Dai, H.~Yang, and Y.~Wang, ``{Ada3D} : Exploiting the spatial redundancy with adaptive inference for efficient {3D} object detection,'' in \emph{International Conference on Computer Vision (ICCV)}.\hskip 1em plus 0.5em minus 0.4em\relax Paris, France: IEEE, Oct. 2023, pp. 17\,682--17\,692.

\bibitem{wu2017automatic}
J.~Wu, H.~Xu, and J.~Zheng, ``Automatic background filtering and lane identification with roadside {LiDAR} data,'' in \emph{International Conference on Intelligent Transportation Systems (ITSC)}.\hskip 1em plus 0.5em minus 0.4em\relax Yokohama, Japan: IEEE, Oct. 2017.

\bibitem{chen2022focala}
Y.~Chen, Y.~Li, X.~Zhang, J.~Sun, and J.~Jia, ``Focal sparse convolutional networks for {3D} object detection,'' in \emph{Conference on Computer Vision and Pattern Recognition (CVPR)}.\hskip 1em plus 0.5em minus 0.4em\relax New Orleans, LA, USA: IEEE, Jun. 2022, pp. 5418--5427.

\bibitem{liu2023bevfusion}
Z.~Liu, H.~Tang, A.~Amini, X.~Yang, H.~Mao, D.~Rus, and S.~Han, ``{BEVFusion}: Multi-task multi-sensor fusion with unified bird's-eye view representation,'' in \emph{International Conference on Robotics and Automation (ICRA)}.\hskip 1em plus 0.5em minus 0.4em\relax London, UK: IEEE, Jul. 2023, pp. 2774--2781.

\bibitem{fong2022panoptic}
W.~K. Fong, R.~Mohan, J.~V. Hurtado, L.~Zhou, H.~Caesar, O.~Beijbom, and A.~Valada, ``Panoptic {nuScenes}: A large-scale benchmark for {LiDAR} panoptic segmentation and tracking,'' \emph{IEEE Robotics and Automation Letters}, vol.~7, no.~2, pp. 3795--3802, Apr. 2022.

\bibitem{yin2021centerbased}
T.~Yin, X.~Zhou, and P.~Kr{\"a}henb{\"u}hl, ``Center-based {3D} object detection and tracking,'' in \emph{Conference on Computer Vision and Pattern Recognition (CVPR)}.\hskip 1em plus 0.5em minus 0.4em\relax Nashville, TN, USA: IEEE, Jun. 2021, pp. 11\,779--11\,788.

\bibitem{lang2019pointpillars}
A.~H. Lang, S.~Vora, H.~Caesar, L.~Zhou, J.~Yang, and O.~Beijbom, ``{PointPillars}: Fast encoders for object detection from point clouds,'' in \emph{Conference on Computer Vision and Pattern Recognition (CVPR)}.\hskip 1em plus 0.5em minus 0.4em\relax Long Beach, CA, USA: IEEE, 2019, pp. 12\,689--12\,697.

\bibitem{zhu2020ssn}
X.~Zhu, Y.~Ma, T.~Wang, Y.~Xu, J.~Shi, and D.~Lin, ``{SSN}: Shape signature networks for multi-class object detection from point clouds,'' in \emph{European Conference on Computer Vision (ECCV)}.\hskip 1em plus 0.5em minus 0.4em\relax Glasgow, UK: Springer, Apr. 2020, pp. 581--597.

\end{thebibliography}


\end{document}